\documentclass{midl} 

\usepackage{booktabs,multirow}
\usepackage{colortbl}\definecolor{oursrow}{HTML}{E6F0FB}
\usepackage{amsmath}
\usepackage{textcomp,xspace}
\usepackage{placeins}
\usepackage{float}
\usepackage{needspace}
\newcommand{\um}{\,\textmu m\xspace}
\usepackage{mwe} 
\jmlrvolume{-- Under Review}
\jmlryear{2027}
\jmlrworkshop{Full Paper -- MIDL 2027 submission}
\editors{Under Review for MIDL 2027}

\title[SmearLens: Cell-Guided Region Selection]{SmearLens: Cell-Guided Region Selection\\for Bone Marrow Smears}

\midlauthor{\Name{Afshin Bozorgpour\nametag{$^{1}$}} \Email{afshin.bozorgpour@ur.de}\\
\Name{Edgar Jost\nametag{$^{2,3}$}} \Email{ejost@ukaachen.de}\\
\Name{Dorit Merhof\nametag{$^{1,4}$}} \Email{dorit.merhof@ur.de}\\
\addr $^{1}$ Faculty of Informatics and Data Science, University of Regensburg, Germany\\
\addr $^{2}$ Department of Hematology, Oncology, Hemostaseology and Stem Cell Transplantation, Medical School, RWTH Aachen University, Aachen, Germany\\
\addr $^{3}$ Center for Integrated Oncology Aachen Bonn Cologne D\"usseldorf, Aachen, Germany\\
\addr $^{4}$ Fraunhofer Institute for Digital Medicine MEVIS, Bremen, Germany
}

\hypersetup{hypertexnames=false}
\begin{document}
\lefthyphenmin=2
\righthyphenmin=3

\maketitle

\begin{abstract}
A bone marrow differential can be biased when the fields selected for counting underrepresent a cell lineage. Experts mark only a subset of usable fields, so annotation agreement alone cannot establish whether a sample is representative. We present \emph{SmearLens}, a field selector that learns from expert choices and cellular measurements. Two frozen encoders rank fields relative to their slide and surrounding tissue. Agreement between their rankings determines the weight of expert guidance. A cell-scale atlas supervises a complementary regional predictor and inspects only shortlisted fields at inference. Trained on Cohort~A, SmearLens achieves an AUC of .802 for expert counting fields at B and .815 for a cell-derived reference at C. Mean external AUC rises from .759 for the strongest baseline to .809. On 36 slides from A, we sample 2\% of unmarked tissue and compare cell-type proportions from an independent probe with expert counts. Mean total variation distance falls from .294 for the best ranking-only baseline to .245. With identical refinement, SmearLens yields lower distances in 17 of 18 comparisons across training cohorts, baselines and budgets. Selecting four fields requires cell-scale inspection of about 1\% of candidates at A. Code and trained models are available at \url{https://github.com/xmindflow/smearlens}.
\end{abstract}

\begin{keywords}
bone marrow smears, region selection, foundation models, domain shift, differential cell counting
\end{keywords}

\section{Introduction}

A bone marrow differential reports the proportions of different cell types among the nucleated cells counted on a smear. To obtain this count, hematologists examine fields along cellular trails where cells are well separated, morphological detail is preserved and few cells are smudged~\cite{lee2008icsh}. Digital pipelines also select fields before detecting and classifying cells~\cite{tayebi2022hct,lewis2023bma,wang2022marrowdetect}. This first step determines which cells enter the differential. Even a perfect classifier cannot correct for a lineage systematically missed during sampling.

\begin{figure}[!t]
\centering
\includegraphics[width=\linewidth]{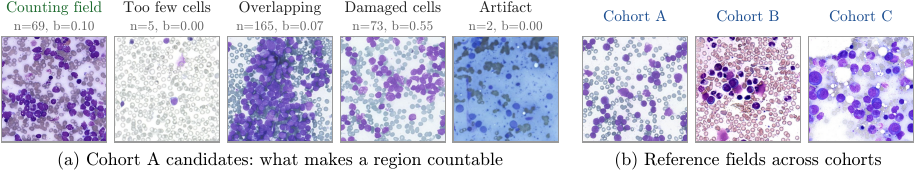}

\caption{(a) Atlas-estimated nucleated-cell count $n$ and damaged fraction $b$ in Cohort~A. (b) Expert counting fields at A and B and a cell-annotated field at C.}\label{fig:problem}
\end{figure}

Cell density alone can be misleading. The counting field and the damaged field in Fig.~\ref{fig:problem}a contain similar estimated numbers of nucleated cells (69 and 73), yet their damaged fractions differ more than fivefold (.10 and .55). The field with the most cells is so crowded that individual cells are difficult to distinguish. Differences in preparation, staining and scanning further alter the appearance of suitable fields across cohorts (Fig.~\ref{fig:problem}b). Selectors trained on one cohort's expert choices may capture local appearance and preferences alongside suitability, limiting transfer~\cite{stacke2021domainshift,zhang2026hospitalbias}.  

Expert annotations capture only part of what makes a field suitable. An examiner may visit just one of two equally usable fields. Ranking the other first reduces agreement with the annotations even if it leaves the differential unchanged. We therefore assess both the cellular content of unmarked fields and how closely their cell-type proportions match the expert differential at a fixed sampling budget.

We present \emph{SmearLens}, a field selector that learns from expert choices and cell-level annotations. We make three contributions. (i) We use a cell-scale atlas to supervise a regional predictor of field suitability, reserving direct cellular inspection for shortlisted fields at inference. (ii) We rank each field relative to its slide and surrounding tissue, weighting expert guidance by the agreement between two frozen encoders. (iii) We compare SmearLens with 17 methods across three cohorts and separate the effects of ranking and refinement by applying the same cellular checks to competing rankings.

\Needspace{5\baselineskip}
\section{Related work}
In whole-slide marrow analysis, \citet{tayebi2022hct} fine-tune DenseNet-121 on expert field suitability labels. \citet{lewis2023bma} train EfficientNetV2-S to distinguish cellular trails, marrow particles, hemodilute areas and glass before estimating an eleven-component differential. TCNet~\cite{wang2024tcnet} adds texture and contour supervision. \citet{vfmbmadcc2025} combine smear body--tail segmentation, TCNet and cell analysis and report results on five slides from a second hospital. Recent diagnostic pipelines include a learned quality stage~\cite{chen2026twostage,yan2026allocate}. HistoQC~\cite{janowczyk2019histoqc} and GrandQC~\cite{weng2024grandqc} detect artifacts and tissue in H\&E sections but do not assess cellular suitability. A sharply focused field can still contain too few intact cells or too many overlapping nuclei for reliable counting.

Frozen pathology and general-vision encoders support linear prediction heads~\cite{chen2024uni,lu2024conch,filiot2024phikonv2,karasikov2025midnight,simeoni2025dinov3}. Their features can also encode hospital identity~\cite{zhang2026hospitalbias,lin2025institution}, a form of acquisition shift~\cite{stacke2021domainshift}. Approaches to mitigating this shift include stain normalization, adversarial disentanglement~\cite{zhang2026hospitalbias} and feature alignment~\cite{sun2016coral,li2018adabn}. We instead use each smear as its own reference. Standardizing features across its candidates lets us compare fields on the same slide without updating the encoders or pooling data from a new hospital.

\citet{manescu2026milca} use weak supervision at the field level in malaria microscopy. In whole-slide classification, patch aggregation and contextual features help identify diagnostic evidence~\cite{ilse2018attention,rahman2026dtc,lolos2026context}. A patch containing a diagnostic cell may receive high attention even when neighboring nuclei overlap and are difficult to count. Cell classifiers and segmentation models~\cite{matek2021marrow,koch2024dinobloom,stringer2021cellpose,pachitariu2025cpsam} provide measurements from which we derive field-level pseudo-labels~\cite{lee2013pseudo}. These measurements supervise field ranking during training and guide the final selection at inference.

\section{Materials and methods}\label{sec:data}\label{sec:method}
\subsection{Cohorts and reference standards}

The three cohorts differ in preparation and scanning (Table~\ref{tab:data}). Cohort~A is the public pediatric leukemia cohort of \citet{hoefener2025bmwsi}, comprising centrally scanned, Pappenheim-stained smears from seven German university hospitals. The atlas and its reference thresholds use 62 annotated slides disjoint from the 182 ranking slides (one ranking slide per patient). Cohorts~B and C are in-house datasets from two further hospitals with a different smearing technique. Use of the in-house cohorts was covered by ethics approval. 

\begin{table}[!htbp]
\centering
\caption{Candidate pools before filtering. At C, positives here have at least one annotated cell. The primary analysis requires three cells and excludes intermediate counts.}\label{tab:data}
\setlength{\tabcolsep}{2pt}
\begin{tabular*}{\linewidth}{@{\extracolsep{\fill}}llrrl@{}}
\toprule
Cohort & Scan (\um/px) & Slides & Total (positive) & Reference\\
\midrule
A & Pannoramic, 0.11 & 182 & 133359 (2576) & counting fields\\
B & Aperio Versa, 0.55 & 9 & 18471 (779) & counting fields\\
C & Aperio format, 0.086 & 28 & 57720 (8890) & annotated cells\\
\bottomrule
\end{tabular*}
\end{table}

All selectors rank square candidates $r$. At Cohorts~A and B, 193\um squares form a lattice over the tissue of a 1.83\um/px overview (tissue share $\ge0.3$). The 88.8\um step at A produces overlap. At B, we augment 2000 random squares per slide with all squares centered in counting fields. We also test the 18000 random squares alone (Appendix~\ref{app:extra}). Cohort~C uses 176\um squares on the cell-annotation grid.

At A and B, experts mark counting fields ($<0.1$\,mm$^2$) and larger regions around marrow particles (up to 30\,mm$^2$). We label a candidate positive only if its center lies in a counting field, where the expert performed the differential. At C, the presence of annotated cells serves as a proxy for field suitability. A candidate is positive with at least three annotated cells and negative with none. Those with one or two cells are scored but excluded from training and metrics. The primary threshold $k=3$ is the first count above the median of two in annotated regions, yielding 3111 positives across 27 slides (6.0\%, Table~\ref{tab:app_k}). 

\subsection{Overview}

\begin{figure}[!t]
\centering
\includegraphics[width=\linewidth]{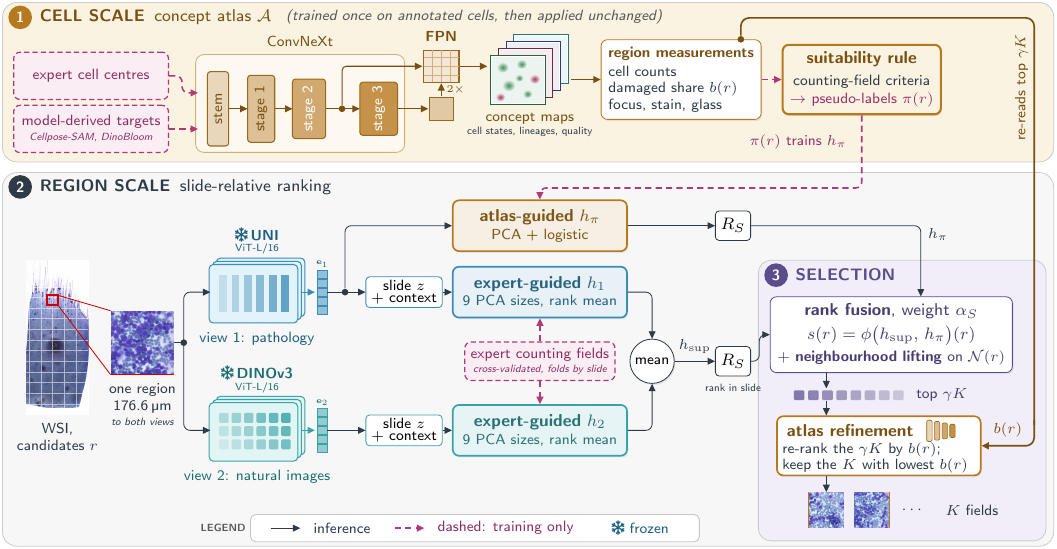}
\caption{SmearLens integrates (1) cell-scale supervision, (2) regional ranking and (3) selective refinement. Dashed arrows denote training-only operations.}\label{fig:overview}
\end{figure}

SmearLens selects $K$ fields from a slide $S$ in two stages (Fig.~\ref{fig:overview}). From the same regional crops, separate heads predict where experts would count and which fields meet atlas-derived criteria. We fuse the rankings and use neighboring scores to form a shortlist. The atlas then inspects these fields at cell scale and retains those with the lowest estimated damage.

\subsection{Expert-guided ranking}

We encode the same crop with UNI~\cite{chen2024uni}, trained on histopathology images, and DINOv3~\cite{simeoni2025dinov3}, trained on natural images. We $\ell_2$-normalize each embedding and standardize each coordinate across candidates on the same slide. The constant $\epsilon$ stabilizes the denominator.
\begin{equation}
\tilde{x}_{m,j}(r)=\frac{x_{m,j}(r)-\mu_{S,m,j}}{\sigma_{S,m,j}+\epsilon},\qquad
\mathbf{c}_m(r)=\operatorname{std}_S\Big(\tfrac{1}{|\mathcal{N}(r)|}\textstyle\sum_{r'\in\mathcal{N}(r)}\tilde{\mathbf{x}}_m(r')\Big).
\label{eq:region_features}
\end{equation}
Label-free standardization removes coordinate-wise slide offsets and scales. $\mathcal{N}(r)$ contains other candidates centered within two field widths of $r$. If it is empty, we use the region's own embedding for context. Linear heads score regions and their context, averaging ranks over a fixed set $G$ of PCA dimension pairs per view.
\begin{equation}
\begin{aligned}
\ell_{m,p,q}(r)&=\mathbf{w}_{m,p,q}^\top\big[P_{m,p}\tilde{\mathbf{x}}_m(r);\,Q_{m,q}\mathbf{c}_m(r)\big]+b_{m,p,q},\\
h_m(r)&=\tfrac{1}{|G|}\textstyle\sum_{(p,q)\in G}R_S(\ell_{m,p,q})(r),\quad
h_{\mathrm{sup}}(r)=\tfrac12\big(h_1(r)+h_2(r)\big).
\end{aligned}
\label{eq:expert_head}
\end{equation}
Here $R_S(x)(r)$ is the ascending rank of $x(r)$ within slide $S$ divided by the candidate count (ties averaged), so $h_1$ and $h_2$ share a rank scale. 
Each head uses class-balanced, $\ell_2$-regularized logistic regression with PCA dimensions from Sec.~\ref{sec:impl}. $P$ and $Q$ project regional and context features onto training-set principal components.

\subsection{Atlas-guided learning}

The atlas uses a ConvNeXt backbone~\cite{liu2022convnext} and a feature pyramid~\cite{lin2017fpn} at strides 8 and 16. The fully convolutional design accepts larger crops at inference. We keep the pixel spacing fixed so that cells retain the same scale in pixels as during training. Fifteen $1\times1$ output maps predict intact, smudged, damaged and unusable nucleated cells, six lineages, megakaryocytes, platelets, spicules, artifacts and any object. They are trained on expert cell centers with a center-point focal loss~\cite{zhou2019objects,lin2017focal}. Auxiliary maps distilled from Cellpose-SAM~\cite{pachitariu2025cpsam} and DinoBloom~\cite{koch2024dinobloom} extend supervision beyond the annotated areas, and dense maps describe glass, unresolved stain, object cover and focus (Appendix~\ref{app:impl}). Local maxima give counts $n_k(r)$ for intact (in), smudged (sm) and damaged (dm) cells. We set the damaged fraction $b(r)$ to one when all three counts are zero.
\begin{equation}
b(r)=\frac{n_{\mathrm{sm}}(r)+n_{\mathrm{dm}}(r)}{n_{\mathrm{in}}(r)+n_{\mathrm{sm}}(r)+n_{\mathrm{dm}}(r)}.
\label{eq:broken_share}
\end{equation}
We defined six field suitability criteria in consultation with hematologists and laboratory staff. The first three assess image quality and the remaining three assess cellular content. We assign the pseudo-label $\pi(r)=1$ when all six conditions hold and 0 otherwise.
\begin{equation}
\begin{aligned}
&f(r)\ge\tau_f(S),\quad u(r)\le\tau_u(S),\quad g(r)\le\tau_g,\\
&n_{\mathrm{in}}(r)\ge n_{\min},\quad b(r)\le T_b,\quad c_-T_n\le n_{\mathrm{nuc}}(r)\le c_+T_n.
\end{aligned}
\label{eq:pseudo_labels}
\end{equation}
Here $f$, $u$ and $g$ denote focus, unresolved stain and glass. Focus and stain use slide quantiles. $T_n$ and $T_b$ are the median nucleated count and damaged share of source counting fields. The atlas-guided head $h_\pi$ uses PCA and logistic regression on $\ell_2$-normalized UNI features. We omit slide standardization to preserve information about absolute cell counts.

\subsection{Cell-guided selection}

We combine the expert and atlas rankings on a common percentile scale. The weight $\alpha_S$ shifts the balance toward expert guidance when the two encoders agree on the ordering of fields and toward the atlas when their rankings diverge.
\begin{equation}
s(r)=\phi(h_{\mathrm{sup}},h_\pi)(r)=R_S\!\big[\alpha_S R_S(h_{\mathrm{sup}})+(1-\alpha_S)R_S(h_\pi)\big](r),\quad \alpha_S=\frac{2\rho_S}{1+\rho_S},
\label{eq:rank_fusion}
\end{equation}
Here $\rho_S$ is the Spearman correlation between $h_1$ and $h_2$ across slide candidates, set to zero if negative or undefined. The Spearman--Brown formula~\cite{spearman1910correlation,brown1910reliability} motivates this weighting heuristic. Usable fields often cluster, so we move each score a fraction $\beta$ toward its neighborhood mean if that mean is higher. Isolated peaks retain their scores even in sparsely populated areas.
\begin{equation}
s'(r)=s(r)+\beta\,\max\!\Big(0,\;\tfrac{1}{|\mathcal{N}(r)|}\textstyle\sum_{r'\in\mathcal{N}(r)}s(r')-s(r)\Big).
\label{eq:lift}
\end{equation}
For a field without neighbors, $s'=s$. We suppress overlap and retain the top $\gamma K$ fields. The atlas reads these fields from the native scan and selects the $K$ with the lowest $b(r)$. Empty regions are retained only if fewer than $K$ contain cells. 

\section{Experimental setup}\label{sec:exp}
\subsection{Ranking and transfer protocol}\label{sec:impl}
We develop SmearLens on Cohort~A, training the atlas on 62 slides and evaluating regional heads on 182 other slides by five-fold, slide-grouped cross-validation. We apply the A-trained models unchanged to B and C. Before refinement, we report mean within-slide AUC and recall in each slide's top 20\% of candidates (R@20).

In a separate analysis of expert-head transfer, we train the expert heads and six frozen-encoder baselines on each cohort in turn. The atlas and $h_\pi$ remain trained on A, with $h_\pi$ cross-fitted there. We use five slide-grouped folds at C. At B, we split seven cases across three folds, keeping all slides from each case together.

We evaluate GrandQC and the released marrow DenseNet-121 without retraining. We also fine-tune DenseNet-121 on our counting-field labels. Fitted baselines use the same labels and folds with 80\% training subsets, whereas in-domain SmearLens uses full folds. Matched 80\% subsets yield similar AUC for SmearLens (Appendix~\ref{app:explore}). We tune only the lifting weight $\beta\in\{0,.25,\dots,1\}$ by source cross-validation (nested for in-domain tests), reusing the value selected for the single PCA pair variant. The regional encoders receive centered 176.6\um crops resized to $224\times224$ pixels. For the atlas, we resample native scans to 0.46\um/px for both training and refinement (Appendix~\ref{app:impl}). Regional and context PCA dimensions are (16, 32, 64) and (8, 16, 32). We average ranks over all nine dimension pairs per encoder, set $\gamma=2$ and use three seeds where applicable.

Primary model selection uses only A. Slide statistics and encoder agreement require no target labels. Paired comparisons use seed averages by slide (by case at B), with exploratory Wilcoxon tests or bootstrap intervals at the unadjusted 5\% level.

\subsection{Field selection and downstream evaluation}
On 182 slides from A, we select four non-overlapping fields per slide and compare against UNI, DINOv3 and UNI2-h. We record the fraction of selected fields centered inside counting fields (CF), the atlas-estimated intact count per field, probe-estimated damage, the fraction of sparse fields ($<10$ intact cells) and the extra time spent on refinement per slide.

Only A provides reference myelograms. For this evaluation, 38.6\um tiles inherit regional scores. Automated selectors cover 2\% (approximately the expert-field area) or 5\% of unmarked tissue by union area. SmearLens removes the more damaged half of the top $2\times$ budget, while comparators use ranking alone. On 36 slides, we compare area-weighted cell-type proportions with expert myelograms using total variation distance $\mathrm{TV}=\frac12\sum_k|p_k-q_k|$ and DinoBloom probes cross-fitted at A (local) or trained independently on external cells~\cite{matek2021marrow}. We measure absolute blast-share error with the independent probe and damage with the local probe. To isolate the contribution of the initial ranking, we repeat the comparison with the same atlas refinement for each selector.

\section{Results}\label{sec:res}
\subsection{Region ranking across cohorts}
\begin{table}[!b]
\centering
\caption{Ranking before refinement with A training. Ext.\ averages AUC at B and C. Bold and underline mark the two highest scores in each column.}\label{tab:main}
\setlength{\tabcolsep}{1pt}
\begin{tabular*}{\linewidth}{@{\extracolsep{\fill}}lcc!{\color{gray!60}\vrule}cc!{\color{gray!60}\vrule}ccc@{}}
\toprule
& \multicolumn{2}{c}{A (source)} & \multicolumn{2}{c}{B (external)} & \multicolumn{2}{c}{C (external)} & Ext.\\
\cmidrule(lr){2-3}\cmidrule(lr){4-5}\cmidrule(lr){6-7}
Method & AUC$^{\uparrow}$ & R@20$^{\uparrow}$ & AUC$^{\uparrow}$ & R@20$^{\uparrow}$ & AUC$^{\uparrow}$ & R@20$^{\uparrow}$ & AUC$^{\uparrow}$\\
\midrule
\multicolumn{8}{@{}l}{\textit{Released models (no training on our counting-field labels)}}\\
GrandQC~\cite{weng2024grandqc} & .589 & .30 & .542 & .23 & .517 & .25 & .530\\
DenseNet-121~\cite{tayebi2022hct} & .797 & .61 & .686 & .35 & .706 & .37 & .696\\
\midrule
\multicolumn{8}{@{}l}{\textit{Adapted marrow region classifiers, fine-tuned}}\\
DenseNet-121~\cite{tayebi2022hct} & .834 & .71 & .671 & .42 & .749 & .52 & .710\\
EfficientNetV2-S~\cite{lewis2023bma} & .829 & .69 & .698 & .46 & .715 & .46 & .707\\
TCNet~\cite{wang2024tcnet} & .837 & .72 & .681 & .43 & .751 & .50 & .716\\
U-Net + TCNet~\cite{vfmbmadcc2025} & .811 & .67 & .720 & .45 & .687 & .44 & .703\\
VGG-16~\cite{chen2026twostage} & .884 & \underline{.80} & .662 & .38 & .712 & .48 & .687\\
ALLocate CNN~\cite{yan2026allocate} & .877 & .78 & .698 & .38 & .758 & \underline{.53} & .728\\
DeepHeme R50~\cite{sun2025deepheme} & .841 & .72 & .669 & .39 & .752 & .52 & .710\\
\midrule
\multicolumn{8}{@{}l}{\textit{Frozen foundation models + linear head}}\\
UNI~\cite{chen2024uni} & .882 & \underline{.80} & .711 & .46 & .713 & .42 & .712\\
UNI2-h~\cite{uni2h2025} & .881 & \underline{.80} & \underline{.753} & \underline{.48} & .765 & .52 & \underline{.759}\\
CONCH~\cite{lu2024conch} & .879 & .79 & .686 & .42 & .701 & .40 & .693\\
Phikon-v2~\cite{filiot2024phikonv2} & \underline{.887} & \underline{.80} & .674 & .34 & \underline{.783} & .51 & .729\\
Midnight~\cite{karasikov2025midnight} & .882 & .79 & .709 & .45 & .701 & .40 & .705\\
DINOv3~\cite{simeoni2025dinov3} & .878 & .79 & .703 & .44 & .706 & .41 & .705\\
DinoBloom-B~\cite{koch2024dinobloom} & .871 & .76 & .698 & \underline{.48} & .691 & .40 & .695\\
\midrule
UNI reference pool~\cite{adami2024ashroi} & .857 & .74 & .660 & .40 & .675 & .35 & .668\\
\midrule
\rowcolor{oursrow}\textbf{SmearLens (ours)} & \textbf{.918} & \textbf{.88} & \textbf{.802} & \textbf{.61} & \textbf{.815} & \textbf{.57} & \textbf{.809}\\
\bottomrule
\end{tabular*}
\end{table}

\begin{figure}[!t]
\centering
\includegraphics[width=.925\linewidth]{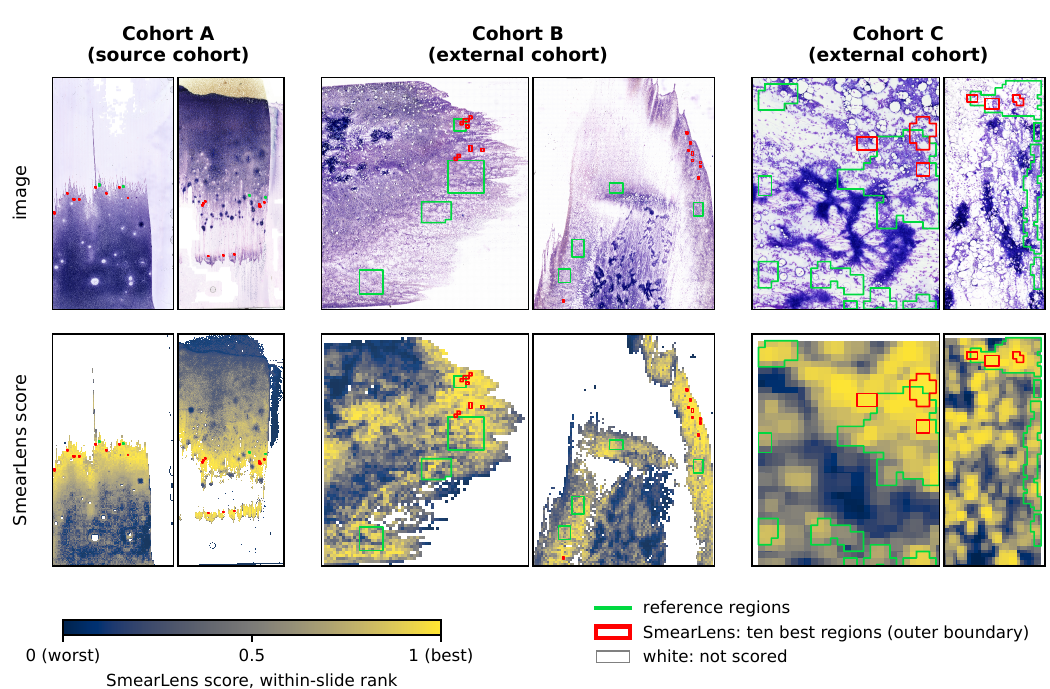}
\caption{Pre-refinement ranks with A training. Green marks reference regions (cell-derived at C), red the top ten and white unscored areas.}\label{fig:qualitative}
\end{figure}

Trained on A, SmearLens achieves the highest AUC and recall on all three cohorts (Table~\ref{tab:main}, Fig.~\ref{fig:qualitative}). Mean external AUC rises from .759 with UNI2-h to .809. At B, recall in the top fifth rises from .48 to .61, although the AUC difference from UNI2-h is inconclusive across seven cases ($p=.156$). Restricting B to 18{,}000 randomly sampled candidates removes the dependence of the pool on expert marks. On this pool, SmearLens achieves .832 AUC compared with .788 for the strongest frozen baseline.

At C, recall rises from .53 to .57 at the primary threshold $k=3$. SmearLens exceeds the best non-atlas comparator in AUC at each of the six thresholds (Table~\ref{tab:app_k}). Across six transfer directions, mean AUC is .826 versus .777 for the best tuned non-atlas comparator (Tables~\ref{tab:swapsum} and~\ref{tab:app_audit}). AUC ranges from .771 (B to C) to .895 (C to A).

\subsection{Cellular content and refinement cost}
\begin{table}[!t]
\centering
\caption{Four fields per slide at A (182 slides). Time covers refinement only.}\label{tab:selection}
\setlength{\tabcolsep}{2pt}
\begin{tabular*}{\linewidth}{@{\extracolsep{\fill}}llcccccc@{}}
\toprule
Ranking & Selection & Reads & Time (s)$\downarrow$ & CF$\uparrow$ & Intact$\uparrow$ & Damage$\downarrow$ & Sparse$\downarrow$\\
\midrule
Expert fields & all & -- & -- & -- & 36.1 & .075 & .219\\
\midrule
UNI & top four & 0 & 0 & .117 & 35.9 & .076 & .232\\
DINOv3 & top four & 0 & 0 & .120 & 34.4 & .085 & .224\\
UNI2-h & top four & 0 & 0 & .131 & 34.8 & .080 & .231\\
\midrule
Expert-guided & top four & 0 & 0 & .156 & 36.8 & .098 & .192\\
 & refined, $\gamma=2$ & 8 & 2.83 & .148 & 42.3 & .071 & .174\\
\midrule
\rowcolor{oursrow}SmearLens & top four & 0 & 0 & .186 & 42.5 & .086 & .166\\
\rowcolor{oursrow} & \textbf{refined, $\gamma=2$} & 8 & 2.83 & .140 & 45.7 & .066 & .152\\
\bottomrule
\end{tabular*}
\end{table}

On 50 held-out A slides, atlas estimates correlate with expert intact counts ($.99$) and damage fractions ($.89$, Appendix~\ref{app:atlas}). After refinement, CF falls from .186 to .140 as estimated intact yield rises from 42.5 to 45.7 cells per field. Damage measured by a separate cell probe falls from .086 to .066 (Table~\ref{tab:selection}).

With the same eight reads, the expert-guided shortlist yields 42.3 intact cells and .071 damage. Atlas guidance also reduces the fraction of sparse fields from .174 to .152. These reads cover about 1\% of candidates and add a median 2.83 seconds per slide, most of which goes to reading and resampling the original images.

\subsection{Downstream utility}
\begin{table}[!t]
\centering
\caption{36 slides from A. TV-L and TV-I use local and independent probes. Bold and underline mark first and second among automated selectors per training source. $^*$ better than all baselines, $^\dagger$ worse than expert fields ($p<.05$).}\label{tab:down}
\setlength{\tabcolsep}{2pt}
\begin{tabular*}{\linewidth}{@{\extracolsep{\fill}}cl!{\color{gray!55}\vrule}cccc!{\color{gray!55}\vrule}cccc@{}}
\toprule
& & \multicolumn{4}{c}{2\% coverage} & \multicolumn{4}{c}{5\% coverage}\\
\cmidrule(lr){3-6}\cmidrule(lr){7-10}
Source & Selector & TV-L$\downarrow$ & TV-I$\downarrow$ & Blast$\downarrow$ & Dmg.$\downarrow$ & TV-L$\downarrow$ & TV-I$\downarrow$ & Blast$\downarrow$ & Dmg.$\downarrow$\\
\midrule
-- & Expert fields & .165 & .257 & .219 & .076 & .165 & .257 & .219 & .076\\
\midrule
\multirow{4}{*}{A} & UNI & .143 & \underline{.294} & \underline{.249} & \underline{.056} & \underline{.147} & \underline{.306} & \underline{.266} & \underline{.057}\\
 & DINOv3 & \underline{.141} & .296 & .256 & .074 & \underline{.147} & .312 & .273 & .067\\
 & UNI2-h & .153 & .304 & .261 & .068 & .148 & .312 & .271 & .063\\
\rowcolor{oursrow} & SmearLens & \textbf{.135} & \textbf{.245}$^*$ & \textbf{.206}$^*$ & \textbf{.048}$^*$ & \textbf{.138} & \textbf{.270}$^*$ & \textbf{.233}$^*$ & \textbf{.041}$^*$\\
\midrule
\multirow{4}{*}{B} & UNI & .224 & \underline{.302} & \underline{.258} & .112 & .209 & \underline{.311} & \underline{.271} & .099\\
 & DINOv3 & \underline{.189} & .322 & .281 & .080 & \underline{.173} & .324 & .282 & .075\\
 & UNI2-h & .200 & .365 & .318 & \underline{.053} & .179 & .353 & .312 & \underline{.050}\\
\rowcolor{oursrow} & SmearLens & \textbf{.161}$^*$ & \textbf{.290} & \textbf{.249} & \textbf{.033}$^*$ & \textbf{.168} & \textbf{.305}$^\dagger$ & \textbf{.267}$^\dagger$ & \textbf{.032}$^*$\\
\midrule
\multirow{4}{*}{C} & UNI & \underline{.180} & .280 & .239 & \underline{.073} & \underline{.174} & .299 & .257 & \underline{.065}\\
 & DINOv3 & .195 & \underline{.274} & \underline{.231} & .089 & .182 & \underline{.292} & \underline{.253} & .074\\
 & UNI2-h & .182 & .297 & .248 & .086 & .175 & .302 & .262 & .076\\
\rowcolor{oursrow} & SmearLens & \textbf{.154} & \textbf{.259} & \textbf{.217} & \textbf{.037}$^*$ & \textbf{.159} & \textbf{.279} & \textbf{.241} & \textbf{.036}$^*$\\
\bottomrule
\end{tabular*}
\end{table}

On the 36 slides from A, refined SmearLens yields the lowest mean errors and damage among automated selectors across both budgets and all three training cohorts (Table~\ref{tab:down}). At 2\% coverage with A-trained heads, independent-probe TV falls from .294 for UNI to .272 for unrefined SmearLens and .245 after refinement. Random sampling yields .391. Relative to UNI, the paired reduction in TV after refinement is .049 (95\% slide-bootstrap interval .027 to .073). Blast error falls from .249 to .206 (Appendix~\ref{app:down}).

Applying the same refinement to every ranking isolates the effect of field selection. SmearLens yields lower independent-probe TV in 17 of 18 comparisons (seven significant) on the same slides across three baselines, three training cohorts and two budgets. Refined baselines yield lower damage in seven comparisons, suggesting that refinement accounts for much of the damage reduction. With A-trained heads at 2\% coverage, the TV difference from expert fields is smaller (.245 versus .257) and the paired interval includes zero (Table~\ref{tab:app_down_ms}).

\subsection{Component analysis}
\begin{table}[!t]
\centering
\caption{Component ablation (AUC, three seeds). Ext., Int. and Cross average A$\to$B/C, the three in-domain and six transfer directions, respectively.}\label{tab:ablation}
\setlength{\tabcolsep}{4pt}
\begin{tabular*}{\linewidth}{@{\extracolsep{\fill}}lccc!{\color{gray!60}\vrule}ccc@{}}
\toprule
Setting & A $\uparrow$ & B $\uparrow$ & C $\uparrow$ & Ext.\ $\uparrow$ & Int.\ $\uparrow$ & Cross $\uparrow$\\
\midrule
\rowcolor{oursrow}\textbf{SmearLens (full)} & \textbf{.918} & \textbf{.802} & \underline{.815} & \textbf{.809} & \textbf{.857} & \textbf{.826}\\
w/o neighborhood lifting & \textbf{.918} & .794 & \underline{.815} & \underline{.805} & \underline{.855} & \underline{.822}\\
w/o context view & .915 & .786 & \textbf{.816} & .801 & .841 & .819\\
w/o context and lifting & .914 & .776 & \underline{.815} & .796 & .834 & .811\\
\midrule
Expert-guided only ($\alpha_S=1$) & \underline{.917} & \underline{.797} & .805 & .801 & .851 & .819\\
Atlas only ($\alpha_S=0$, retuned $\beta$) & .749 & .723 & .799 & .761 & .763 & .758\\
\midrule
w/o slide standardization & .899 & .763 & .785 & .774 & .817 & .806\\
w/o UNI & .912 & .772 & .809 & .791 & .840 & .814\\
w/o DINOv3 & .913 & .785 & .774 & .780 & .840 & .811\\
Joint head on concatenated views & .916 & .791 & .787 & .789 & .840 & .814\\
\bottomrule
\end{tabular*}
\end{table}

Removing slide standardization lowers mean external AUC from .809 to .774 (Table~\ref{tab:ablation}). Context adds neighboring features before ranking, whereas lifting adjusts the fused scores. At B, AUC rises from .776 without either component to .794 with context and .802 with both. At C, all four variants yield .815--.816.

A joint head on concatenated features yields .789 external AUC versus .809 for SmearLens. The atlas head alone trails expert guidance (.761 versus .801), yet fusion adds .008. The median expert weight falls from .94 at A to .82 at B/C. With CV-selected PCA, adaptive and constant fusion tie at .821 mean transfer AUC. The adaptive rule achieves this result without a separate search for a fusion weight.

\section{Discussion and conclusion}\label{sec:concl}
Our choice of linear heads reflects their transfer performance. Without context, they achieve .803 mean transfer AUC versus .760 for per-view MLPs and .707 for cross-view attention (Table~\ref{tab:app_capacity}). The atlas improves the shortlist at a fixed inspection cost. Refinement then favors fields with more intact cells by atlas estimates, even as agreement with expert marks declines. Evaluating the resulting differentials helps distinguish these two effects.

Transfer from A to B and C tests field ranking across different smear preparation techniques, scanners and resolutions. Like A, B provides expert counting fields, although its nine slides represent just seven cases. C uses expert cell annotations as a proxy for field suitability. Differential evaluation covers 36 slides from A, with probe balanced accuracies of .70 and .48 and blast errors near 20 percentage points. These estimates support comparisons among automated selectors without establishing equivalence to expert fields.

SmearLens improves field ranking across cohorts while restricting cell-scale inspection to shortlisted fields. On A, the selected fields yield cell-type proportions closer to expert counts than those obtained with the ranking-only baselines.

\clearpage
\bibliography{refs}

\clearpage
\appendix
\raggedbottom
\section{Implementation and atlas validation}\label{app:impl}\label{app:dev}\label{app:atlas}
\paragraph{Regional heads.} Both encoders use ViT-L/16. UNI uses the class token (1,024 dimensions). DINOv3 concatenates it with the mean patch token (2,048 total). In Eq.~\ref{eq:region_features}, $\epsilon=10^{-6}$. Radii are 386\um (A/B) and 352\um (C), with mean neighbor counts 11.5/3.4/11.5. For each PCA-grid pair, PCA is fitted on every fourth training region, followed by class-balanced logistic regression ($C=.1$). The Cohort~A folds use $\mathrm{CRC32}(\text{slide id})\bmod 5$. The final $\beta$ is .25 at A, 1 at B and .75--1 at C. Ranks, $\alpha_S$ and lifting use all slide candidates. Seed SDs (A/B/C) are .000/.000/.003 for SmearLens and .000/.001/.010 for UNI2-h.

\paragraph{Atlas training.} The atlas uses the DINOv3 pretrained stem and first three stages of ConvNeXt-S, with 96, 192 and 384 channels at strides 4, 8 and 16, respectively. Lateral $1\times1$ convolutions project strides 8 and 16 to 128 channels. Upsampling and addition precede $3\times3$ and $1\times1$ convolutions on a 3.68\um grid. Fifteen expert maps use center-point focal loss (Gaussian $\sigma$ one grid cell) within exhaustively annotated rectangles. Fifteen teacher maps (Cellpose-SAM objects weighted by a nucleated-cell classifier and DinoBloom state/lineage heads) and four dense maps use smooth-$L_1$ regression ($\lambda=5$). Training crops span 176.6\um ($384\times384$ pixels at 0.46\um/px). Half come from expert regions. We use flips only. We train for 6,000 steps in batches of 16 using AdamW with a one-cycle schedule ($10^{-4}$ backbone, $5\times10^{-4}$ heads, weight decay .05).

\paragraph{Cell measurements.} At A, we read a 193.2\um field with a 16\um border on each side at level 0. Resampling at 0.46\um/px gives a 420-pixel field within a roughly 490-pixel input. Cell centers are $3\times3$ local maxima above .5. Eq.~\ref{eq:pseudo_labels} uses $\tau_f=Q_{25,S}(f)$, $\tau_u=Q_{50,S}(u)$, $\tau_g=.6$, $n_{\min}=8$, $T_b=.148$, $T_n=78.5$ and $(c_-,c_+)=(.5,1.5)$. Both $T_b,T_n$ are medians from 123 training counting fields. We set the fixed cutoffs in consultation with the hematology team. At A, 9.0\% of candidates are pseudo-positive. Held-out median nucleated counts are 45.8 (expert) and 45.1 (atlas). $h_\pi$ uses PCA-128 on $\ell_2$-normalized UNI features.

\paragraph{Validation and compute.} At A (50 held-out slides, 7,137 cells in 101 regions, match radius 6\um), detection precision/recall are .954/.915, damage/lineage AUC .943/.933 and intact-count/damage correlations .99/.89. Damage/lineage AUCs are .91/.853 on six B slides. At C, AUC is .915 for bare nuclei versus intact typed cells. The atlas has 34M parameters. The 19 heads fit under 2,000 coefficients excluding PCA. The two encoders require 119 GMAC/candidate and the atlas 37 GMAC/refined region. On RTX A5000 one read/resample/detection takes .33 s (atlas pass .004 s). Refining eight fields adds .3\% in estimated GMAC. Processing all $\sim$730 candidates would add 31\% in GMAC and require an estimated 240 seconds per slide on the same hardware.
\paragraph{Downstream implementation.} The local probe uses multinomial logistic regression on DinoBloom-B class tokens (38.6\um tiles, 12 groups, slide-cross-fitted). The independent probe uses \citet{matek2021marrow}, lacks megakaryocytes and rarely predicts damage. Balanced accuracies on A expert cells are .70 (local) and .48 (independent). Reference cells come from expert fields (at least two experts, median 159 cells per slide), favoring those fields in comparisons. Union-area weighting handles overlap. Refinement removes the more damaged half of the top $2\times$ budget and refills. Missing measures use $b=1$. Four-field selection suppresses overlap before and after refinement. 

\section{Comparators and transfer}\label{app:comp}\label{app:extra}

We adapt published classifiers to binary labels. ImageNet-initialized DenseNet-121~\cite{tayebi2022hct}, EfficientNetV2-S~\cite{lewis2023bma}, TCNet~\cite{wang2024tcnet} and DeepHeme ResNet-50~\cite{sun2025deepheme} use balanced batches (32+32), 3,000 AdamW steps ($10^{-4}$, cosine), flips, $90^\circ$ rotations and brightness--contrast jitter. TCNet uses DenseNet-121 with stride-8 texture and contour heads, approximating missing targets by local gray-level SD and Sobel magnitude. For \citet{vfmbmadcc2025}, a U-Net trained on A at 10\um/px prioritizes candidates inside the smear body and tail before TCNet ranking. VGG-16~\cite{chen2026twostage} uses SGD (500 head steps at $5\cdot10^{-3}$, then 2,500 at $5\cdot10^{-4}$). We implement ALLocate~\cite{yan2026allocate} with three conv--ReLU--pool stages (32/64/128 filters), 256/64 hidden units and Adam ($5\cdot10^{-4}$).

Frozen baselines use PCA-128 and balanced logistic regression on raw features. UNI, UNI2-h~\cite{uni2h2025}, Phikon-v2 and DinoBloom-B use class tokens, Midnight and DINOv3 add mean patch tokens, and CONCH uses its pre-projection embedding at 448 pixels. DinoBloom-B uses A training only. \emph{GrandQC}~\cite{weng2024grandqc} scores the normal-tissue share of each crop resampled to 1\um/px. Released Tayebi weights~\cite{tayebi2022hct} score the 176.6\um crop at 224 px by class-logit difference using native normalization. The UNI reference pool~\cite{adami2024ashroi} scores a candidate by its mean cosine similarity to its 32 closest matches among up to 2,000 positive source examples.
\begin{table}[H]
\centering
\caption{Expert-head AUC over three seeds. Int., Cross and Worst summarize in-domain, transfer and minimum transfer AUC. Only row 2 fits $h_\pi$ at B using the A atlas.}\label{tab:swapsum}
\setlength{\tabcolsep}{1pt}
\begin{tabular*}{\linewidth}{@{\extracolsep{\fill}}lccc!{\color{gray!60}\vrule}cccccc!{\color{gray!60}\vrule}ccc@{}}
\toprule
& \multicolumn{3}{c}{In domain} & \multicolumn{6}{c}{Cross-cohort (train$\to$test)} & \multicolumn{3}{c}{Summary}\\ \cmidrule(lr){2-4}\cmidrule(lr){5-10}\cmidrule(lr){11-13}
Method & A & B & C & A$\to$B & A$\to$C & B$\to$A & B$\to$C & C$\to$A & C$\to$B & Int. & Cross & Worst\\
\midrule
\textbf{SmearLens} & \textbf{.918} & \textbf{.817} & .836 & .802 & \underline{.815} & \underline{.842} & .771 & \textbf{.895} & \textbf{.832} & \textbf{.857} & \textbf{.826} & .771\\
$h_\pi$ at B & \textbf{.918} & .806 & \textbf{.839} & .794 & \textbf{.820} & .841 & .773 & \underline{.894} & \underline{.830} & \underline{.854} & \textbf{.826} & .773\\
CV PCA & .915 & \underline{.812} & \underline{.837} & \textbf{.805} & .806 & \textbf{.844} & \underline{.777} & .891 & .803 & \underline{.854} & \underline{.821} & \underline{.777}\\
CV PCA + CV $\alpha$ & \underline{.916} & .787 & .835 & \underline{.803} & .798 & .838 & \textbf{.792} & .892 & .801 & .846 & \underline{.821} & \textbf{.792}\\
\midrule
UNI & .882 & .684 & .789 & .711 & .713 & .799 & .711 & .866 & .773 & .785 & .762 & .711\\
UNI2-h & .881 & .647 & .784 & .753 & .765 & .783 & .598 & .855 & .705 & .771 & .743 & .598\\
CONCH & .879 & .647 & .787 & .686 & .701 & .790 & .702 & .833 & .688 & .771 & .733 & .686\\
Phikon-v2 & .887 & .657 & .807 & .674 & .783 & .715 & .685 & .800 & .698 & .784 & .726 & .674\\
Midnight & .882 & .662 & .801 & .709 & .701 & .750 & .659 & .810 & .712 & .782 & .724 & .659\\
DINOv3 & .878 & .717 & .793 & .703 & .706 & .822 & .643 & .862 & .716 & .796 & .742 & .643\\
\bottomrule
\end{tabular*}
\end{table}

\noindent\emph{Paired tests.} Across nine directions, 49 of 54 paired comparisons favor SmearLens at $p<.05$, with no significant losses. With A training, gains meet this threshold for all 17 comparators at A and C and for seven at B, excluding UNI2-h ($p=.156$). \emph{Annotation-independent pool.} The 18{,}000 random candidates at B include 308 positives in six cases. With C training, AUC is .830 for SmearLens and .804 for the best frozen baseline. 
\section{Robustness and cellular-branch dependence}\label{app:explore}\label{app:public}
\noindent\emph{Matched training subsets.} At 80\% training regions, SmearLens achieves in-domain AUC .918/.821/.835 at A/B/C versus .918/.817/.836 with full folds, with no significant change. The lifting weight is selected with the CV-selected-PCA variant and reused for the ensemble.

\noindent\emph{Comparator tuning.} Nested source-cohort cross-validation on full training folds selects normalization (raw or L2 plus slide standardization), PCA (64/128/256) and $C$ (.01/.1). For the additional cellular branch, fusion weight and $\beta$ are selected by the same procedure. Table~\ref{tab:app_audit} summarizes the corresponding six-direction means. 
\begin{table}[H]\centering
\caption{Comparator audit of cross-cohort mean AUC (six directions). Dashes mark configurations for which no result was reported.}\label{tab:app_audit}
\setlength{\tabcolsep}{6pt}
\begin{tabular*}{\linewidth}{@{\extracolsep{\fill}}lccc@{}}\toprule
Encoder & Fixed & Tuned & Tuned + cellular branch\\\midrule
Phikon-v2 & .726 & .770 & .812\\
UNI & .762 & .767 & .807\\
UNI2-h & .743 & .762 & .801\\
DINOv3 & .742 & .759 & .797\\
UNI $\oplus$ DINOv3 & -- & .777 & .813\\
SmearLens & \textbf{.826} & -- & --\\\bottomrule
\end{tabular*}\end{table}
\noindent\emph{Fusion and low-AUC slides.} Adaptive versus constant fusion with CV-selected PCA yields .854/.821 versus .846/.821 (in/cross). With B-trained heads, 15 of 182 A slides have AUC below .6. In this retrospectively selected subset, expert fields average 17.0 intact cells versus 38.8 on other slides. SmearLens selects 24.4 per field, but 45\% remain sparse.

\begin{table}[H]\centering
\caption{AUC at C with A training. We omit fields with $1\le n<k$ annotated cells and report the strongest non-atlas comparator for each $k$.}\label{tab:app_k}
\setlength{\tabcolsep}{4pt}
\begin{tabular*}{\linewidth}{@{\extracolsep{\fill}}lcccccc@{}}\toprule
$k$ & 1 & 2 & 3 & 4 & 5 & 6\\\midrule
Evaluable slides & 28 & 27 & 27 & 26 & 25 & 22\\
Positive rate & .154 & .089 & .060 & .045 & .036 & .030\\
SmearLens & .763 & .800 & .815 & .840 & .859 & .864\\
Best non-atlas comparator & .721 & .758 & .783 & .816 & .838 & .845\\
Atlas-guided head $h_\pi$, no lifting & .739 & .780 & .798 & .831 & .864 & .861\\\bottomrule
\end{tabular*}\end{table}
\noindent\emph{Public-only variant.} Removing $h_\pi$ and refining with a frozen DinoBloom-B damage probe trained on about 30 public cytology sets (excluding A and the independent probe's marrow set) yields damage AUC .84/.89/.80 at A/B/C. In-domain/transfer AUC is .851/.819 versus .857/.826 (full), with 47/54 significant gains versus 49/54. At 2\% budget, independent TV with A/B/C expert-head training is .270/.319/.293 versus .245/.290/.259 with the atlas. 
\section{Downstream and additional analyses}\label{app:down}\label{app:qual}
\noindent\emph{Ranking without refinement.} At 2\% budget (A/B/C head training), rank-only SmearLens yields local TV .157/.159/.163, independent TV .272/.317/.284, blast error .229/.271/.240 and damage .084/.053/.066. All three evaluations use the same 36 slides from A.

\noindent\emph{Matched refinement.} Under matched refinement, SmearLens leads on local TV in 14/18 (two significant) and independent TV in 17/18 comparisons (7 significant), with no significant TV losses. Baselines have lower damage in 7/18 (6 significant, at most .012). At $\gamma=3$ and 4, CF is .110/.089, intact yield 46.8/47.3 and damage .060/.056. Against ranking-only baselines, B/C heads yield 7/12, 7/12 and 5/12 significant gains in local TV, independent TV and blast error. TV differences from expert fields do not establish superiority. At 5\% with B-trained heads, both independent TV and blast error exceed the errors measured inside the expert counting fields on the same slides. 

\begin{table}[H]\centering
\caption{Reductions in independent TV and damage with A training and evaluation (2\% area, 95\% slide-bootstrap intervals). Automated comparators use ranking alone.}\label{tab:app_down_ms}
\setlength{\tabcolsep}{3pt}
\begin{tabular*}{\linewidth}{@{\extracolsep{\fill}}lcc@{}}\toprule
Comparator & TV reduction & Damage reduction\\\midrule
UNI & .049 [.027, .073] & .008 [.001, .016]\\
DINOv3 & .051 [.025, .079] & .025 [.015, .038]\\
UNI2-h & .058 [.031, .085] & .019 [.008, .034]\\
Expert fields & .012 [$-.024$, .047] & .028 [.017, .040]\\
Random unmarked tiles & .146 [.105, .184] & --\\\bottomrule
\end{tabular*}\end{table}

\begin{table}[H]\centering
\caption{Expert-head architectures without context (three seeds). The linear reference uses PCA-24. In/Cross are mean in-domain/transfer AUC, Worst is minimum transfer AUC and W/L counts significant wins/losses against the linear head.}\label{tab:app_capacity}
\setlength{\tabcolsep}{3pt}
\begin{tabular*}{\linewidth}{@{\extracolsep{\fill}}lcccc@{}}\toprule
Variant & In & Cross & Worst & W/L\\\midrule
Linear per view (PCA-24) & .845 & .803 & .735 & --\\
Supervised low-rank projection & .839 & .782 & .733 & 1/2\\
Per-view MLP & .833 & .760 & .662 & 0/5\\
Joint MLP & .813 & .735 & .612 & 0/5\\
Gated fusion & .801 & .714 & .600 & 0/6\\
Cross-view attention & .796 & .707 & .580 & 0/6\\\bottomrule
\end{tabular*}\end{table}
\noindent Neural heads use AdamW, dropout .2 and training-slide early stopping (MLPs 128--64--1 or 256--64--1, attention one layer/four heads). \emph{Maps.} Figure~\ref{fig:qualitative} shows two dense-feature slides each at A and B and two near median AUC at C (seed 0, out of fold at A).

\end{document}